\documentclass[11pt]{article}

\usepackage[preprint]{acl}

\usepackage{times}
\usepackage{latexsym}
\usepackage[T1]{fontenc}
\usepackage[utf8]{inputenc}
\usepackage{microtype}
\usepackage{inconsolata}
\usepackage{graphicx}

\usepackage{amsmath}
\usepackage{amssymb}
\usepackage{algorithm}
\usepackage{algpseudocode}
\usepackage{booktabs}
\usepackage{multirow}
\usepackage{xcolor}
\usepackage{colortbl}
\usepackage{tabularx}

\newcommand{\twoRowHeader}[1]{%
  \multirow{2}{*}[-\dimexpr(\aboverulesep+\cmidrulewidth+\belowrulesep)/2\relax]{#1}}

\newcommand{\method}{\mbox{\textsc{PAP-ACE}}}
\definecolor{ourrow}{gray}{0.92}

\title{PAP-ACE: Intra-Round Early Stopping\\for Token-Efficient Reasoning in Search Agents}

\author{Enbo Wang\thanks{These authors contributed equally.} \quad
  Xinpeng Liu\footnotemark[1] \quad
  Bing Xu \quad Hailong Cao\\
  \bfseries Conghui Zhu \quad Tiejun Zhao \quad Muyun Yang \quad
  Wenhao Jiang\thanks{Corresponding author.}\\
  \normalfont Research Center on Language Technology, HIT\\
  \normalfont\small\ttfamily
  \href{mailto:25S003089@stu.hit.edu.cn}{25S003089@stu.hit.edu.cn}\quad
  \href{mailto:liuxinpeng@stu.hit.edu.cn}{liuxinpeng@stu.hit.edu.cn}}
\hypersetup{
  pdftitle={PAP-ACE: Intra-Round Early Stopping for Token-Efficient Reasoning in Search Agents},
  pdfauthor={Enbo Wang, Xinpeng Liu, Bing Xu, Hailong Cao, Conghui Zhu, Tiejun Zhao, Muyun Yang, Wenhao Jiang}
}

\begin{document}
\maketitle

\begin{abstract}
Reasoning models can spend very different numbers of tokens planning tool calls on the same tasks. A stopping rule that saves tokens on a model prone to overthinking may interrupt useful reasoning on a more concise model. We introduce \method{} (Periodic Action Probing with Agreement and Cross-Entropy), a training-free rule that probes the complete next action at regular token intervals within each round. When consecutive proposals agree, \method{} uses mean token-level cross-entropy to assess the model's current certainty and the stability of its preference. We use the same interval and threshold on Qwen3.5-9B and gpt-oss-20b across six question answering benchmarks. \method{} improves macro F1 over native reasoning on both models while reducing generation by 70.8\% and 30.5\%, respectively. Of the six adaptive policies evaluated, only \method{} lies on the F1--token Pareto frontier on both models. It also achieves the lowest mean latency among adaptive methods on both models.

\end{abstract}

\section{Introduction}
\label{sec:intro}
\begin{figure}[t]
\centering
\includegraphics[width=\columnwidth]{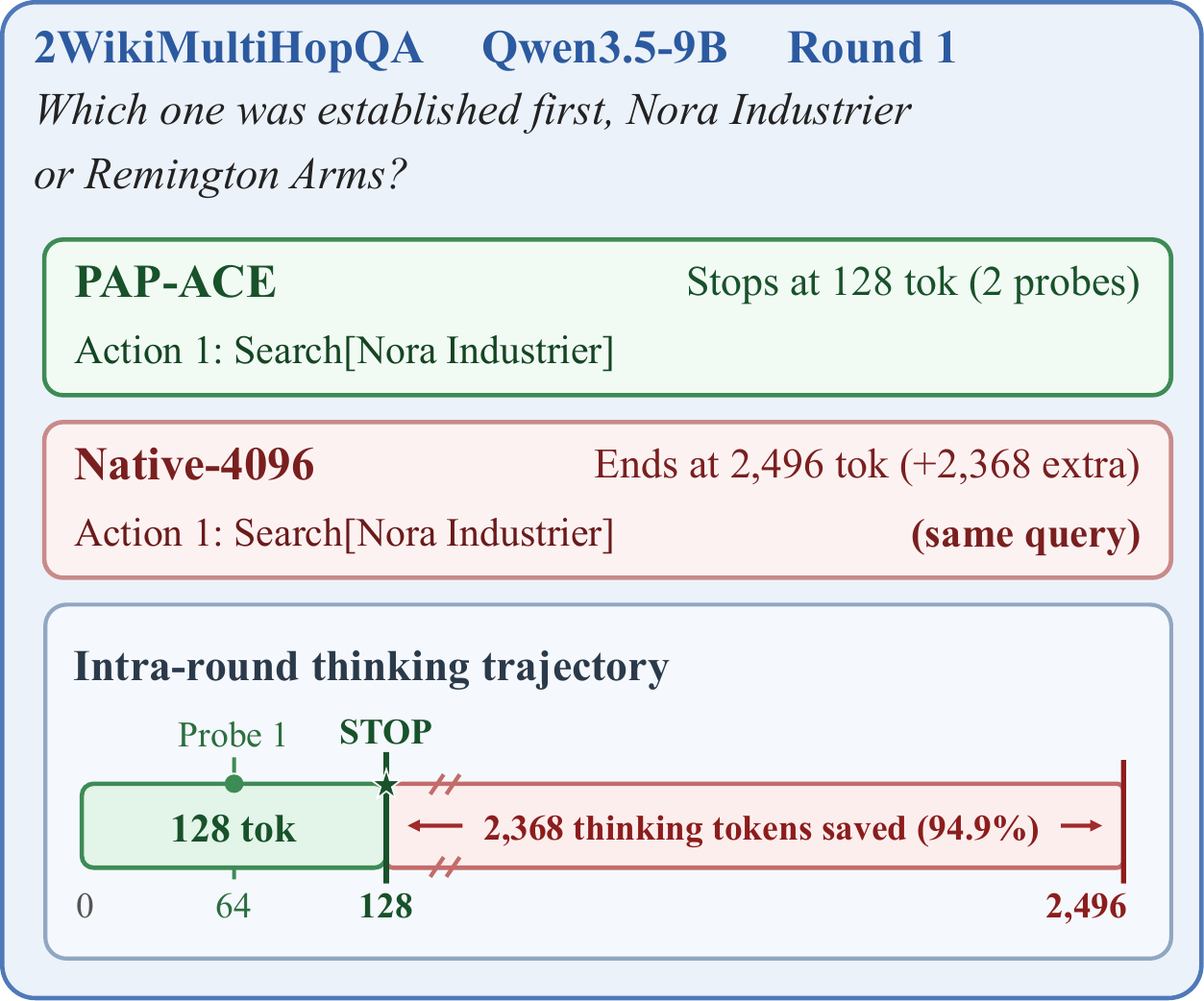}
\caption{Native-4096 allows up to 4,096 thinking tokens per round without early stopping. Starting from identical first-round inputs, \method{} issues the same query with 94.9\% fewer thinking tokens.}
\label{fig:intro_example}
\end{figure}

Search agents help large language models (LLMs) use external information to answer questions that are difficult to address with parametric knowledge alone \citep{yao2023react}. Through retrieval-augmented generation \citep{lewis2020rag} or command-line tools \citep{yang2024sweagent}, search agents enable LLMs to access facts absent from their training data or updated since training, helping them avoid outdated answers and reduce factual hallucinations \citep{vu2024freshllms}. In multi-step question answering, the information needed at each step often depends on evidence retrieved in previous rounds \citep{trivedi2023ircot}. The use of search agents has emerged as an important paradigm for such problems \citep{searchr12025,autosearch2026}. In this paradigm, agents alternate between reasoning and search, autonomously deciding when to search, what to search for, and whether further search is necessary based on the question and the available evidence.

Chain-of-thought reasoning helps LLMs solve complex problems \citep{wei2022cot}, but longer reasoning traces increase computational cost and latency \citep{tale2025,mitra2026eta}. Even for a single question, the amount of reasoning needed can vary across search rounds. In some rounds, the agent must combine several pieces of evidence to identify the next search target. Acting too soon can send the search in the wrong direction. In other rounds, the model may settle on a suitable query early and spend thousands of additional thinking tokens without changing it (Figure~\ref{fig:intro_example}). The challenge of \emph{intra-round early stopping} is to determine when the agent has reasoned enough to take its next action.

\begin{figure*}[t]
\centering
\includegraphics[width=0.9\textwidth]{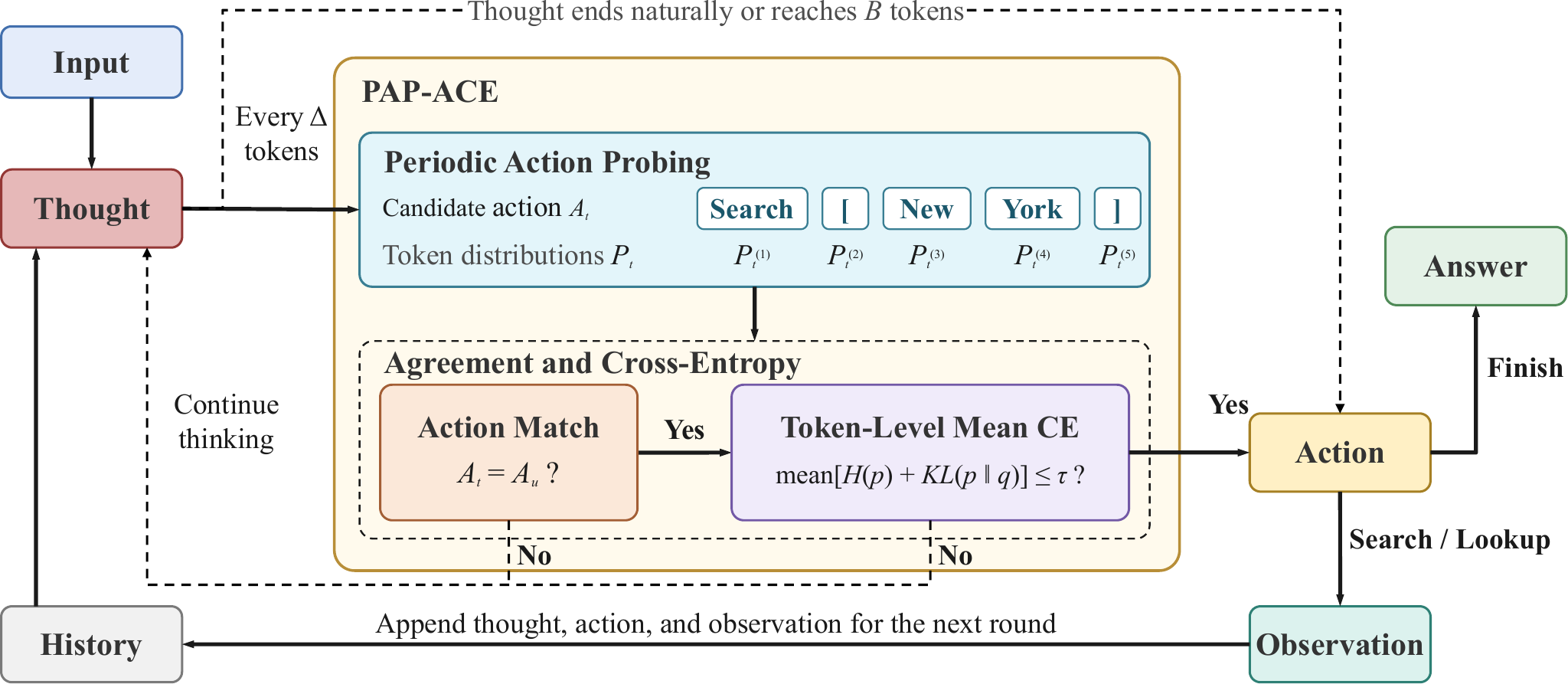}
\caption{\method{} probes the next action every $\Delta$ thinking tokens within a ReAct round. It stops early only when consecutive probes propose the same action and the mean cross-entropy across action tokens is low.}
\label{fig:method_pipeline}
\end{figure*}

Several early stopping methods schedule probes at discourse markers such as \emph{Wait} \citep{deer2025} or at sentence and paragraph boundaries \citep{ac2025,eat2025,lee2026ces}. However, the frequency and placement of these cues vary across models, potentially causing such methods to miss suitable early stopping points. Even with well-timed probes, first-token confidence \citep{eat2025} may indicate the model's intent to initiate a search but cannot reliably establish whether it has determined the specific search target. Agreement across probes \citep{ac2025,lee2026ces} can also be misleading. The model may propose the same query repeatedly even as its preference for the selected entity weakens. Therefore, action agreement alone is insufficient to assess the certainty and stability of the model's next-action prediction.

To address these limitations, we introduce \textbf{\method{}} (\textbf{P}eriodic \textbf{A}ction \textbf{P}robing with \textbf{A}greement and \textbf{C}ross-\textbf{E}ntropy), a training-free method for intra-round early stopping. At fixed intervals of thinking tokens, \method{} probes the model for its complete next action independently of textual cues (Figure~\ref{fig:method_pipeline}). When two consecutive probes yield the same action, \method{} aligns the two token sequences, including the tool name and its argument. At each position, it estimates the cross-entropy between the two next-token distributions conditioned on the same action prefix. With a single threshold on the mean cross-entropy, \method{} jointly assesses the certainty and stability of action predictions. If the mean cross-entropy is at or below this threshold, the agent ends the current round's reasoning and immediately executes the proposed action.

Our work makes three contributions.
\begin{itemize}
\setlength{\topsep}{3pt}
\setlength{\itemsep}{1pt}
\setlength{\parskip}{0pt}
\item We propose \method{}, a training-free rule for intra-round early stopping that uses mean token-level cross-entropy to assess matching action proposals from consecutive probes.
\item With the same interval and threshold on both models, \method{} improves F1 and reduces token use relative to native reasoning on all six benchmarks. It is the only adaptive method on the F1--token Pareto frontier for both models.
\item We show when earlier actions retrieve the same evidence with fewer thinking tokens and when further reasoning leads the agent to revise a repeated query. We measure how the cross-entropy check and final-round guard affect F1 and token use.
\end{itemize}

\section{PAP-ACE}
\label{sec:method}
\label{sec:pap-ace}
\subsection{Problem Formulation}
\label{sec:prelim}

We study early stopping of intra-round reasoning in search agents. Given a question $Q$, a ReAct agent \citep{yao2023react} uses a reasoning model $p_\theta$ to generate a thought and then executes an action in each round. The interaction history at the start of round $n$ is
\begin{equation}
h_n = \bigl(Q,\,(r_k,a_k,o_k)_{k=1}^{n-1}\bigr),
\label{eq:round_history}
\end{equation}
where $r_k$, $a_k$, and $o_k$ denote the thought, the executed action, and the resulting observation in round $k$, respectively. After each tool call, the agent appends $(r_k,a_k,o_k)$ to the history. The \texttt{Finish} action submits the final answer and ends the interaction. Each episode allows up to $R$ rounds with at most $B$ thinking tokens per round.

Under standard decoding, the model generates an action when its thought ends naturally or reaches the limit of $B$ tokens. Let $\mathcal{T}_n$ denote the set of token positions at which the agent may stop reasoning early in round $n$. At each $t \in \mathcal{T}_n$, the information $\mathcal{I}_{n,t}$ available to the agent includes the history $h_n$, the thought prefix $r_{n,\le t}$ of length $t$, and any auxiliary information obtained so far in the round. The stopping policy $\pi(\mathcal{I}_{n,t}) \in \{0,1\}$ determines whether to continue reasoning ($0$) or end the current thought and immediately execute an action ($1$). We define the early stopping time as
\begin{equation}
T_n = \min\{t \in \mathcal{T}_n \mid \pi(\mathcal{I}_{n,t}) = 1\},
\label{eq:stopping_time}
\end{equation}
with $\min\varnothing = \infty$. If $T_n<\infty$, the agent retains the prefix $r_{n,\le T_n}$ as the thought for round $n$ and executes $a_n$. Otherwise, the model follows standard decoding. Our goal is to preserve or improve final answer quality while reducing the total number of tokens generated per question, including probes. We also measure end-to-end latency to see how token savings translate into time savings.

\subsection{Periodic Action Probing}
\label{sec:periodic_probing}

\begin{figure}[t]
\centering
\includegraphics[width=\columnwidth]{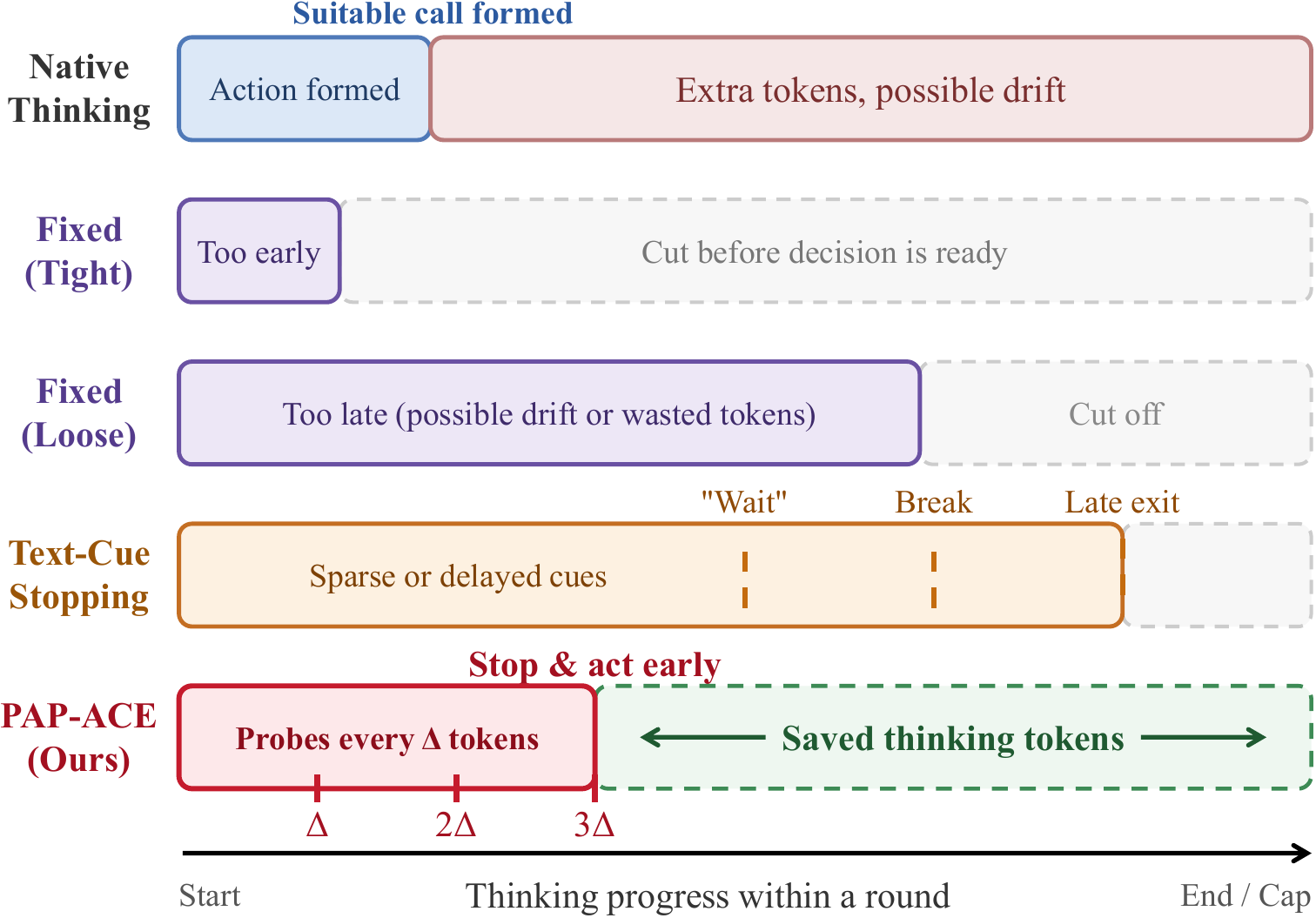}
\caption{Fixed budgets stop reasoning too early or too late, while native reasoning and text cues delay execution. \method{} proposes an incorrect action at $\Delta$, revises it at $2\Delta$, and executes the revised action at $3\Delta$ when it recurs with low mean cross-entropy.}
\label{fig:motivation}
\end{figure}

The amount of reasoning needed to choose an action varies across rounds. As Figure~\ref{fig:motivation} illustrates, a fixed token budget can cut reasoning short before the model has settled on an action or allow it to continue long after the decision is clear. Probes triggered by specific tokens or by sentence or paragraph boundaries can miss suitable stopping points because models differ in when and how often they produce these cues. \method{} therefore schedules probes by counting thinking tokens. The interval between probes is fixed, but the model's action predictions determine when to stop.

\method{} probes the model every $\Delta$ thinking tokens in round $n$ until the agent stops early, the thought ends naturally, or the model reaches the token limit $B$. At each checkpoint $t=\Delta,2\Delta,\ldots$ with $t<B$, we append a model-specific suffix $c_n$ to the thought prefix $r_{n,\le t}$. This suffix closes the reasoning channel and prompts the model for the action in round $n$. The probe context is
\begin{equation}
x_{n,t} = (h_n,r_{n,\le t},c_n).
\label{eq:probe_context}
\end{equation}
If the agent continues reasoning, generation resumes from $r_{n,\le t}$ without the suffix or the candidate action.

We use greedy decoding to generate a complete candidate action, including the action name and its argument. For clarity, we omit the round index $n$ from the notation for candidate actions and their token distributions. At action position $j$, the model conditions on $x_{n,t}$ and the previously decoded action tokens $a_{t,<j}$. The probability of token $v$ and the selected token $a_{t,j}$ are given by
\begin{equation}
\begin{aligned}
P_t^{(j)}(v) &= p_\theta(v \mid x_{n,t},a_{t,<j}),\\
a_{t,j} &= \arg\max_{v\in\mathcal V} P_t^{(j)}(v),
\end{aligned}
\label{eq:probe_distribution}
\end{equation}
where $\mathcal V$ is the model's vocabulary. For a candidate action of length $L$, a valid probe returns the token sequence $A_t=(a_{t,1},\ldots,a_{t,L})$ and the corresponding next-token distributions $P_t=(P_t^{(1)},\ldots,P_t^{(L)})$. We use these outputs to check action agreement and compute cross-entropy across consecutive probes.

\subsection{Action Agreement and Cross-Entropy}
\label{sec:agreement_ce}

\begin{figure*}[t]
\centering
\includegraphics[width=0.9\textwidth]{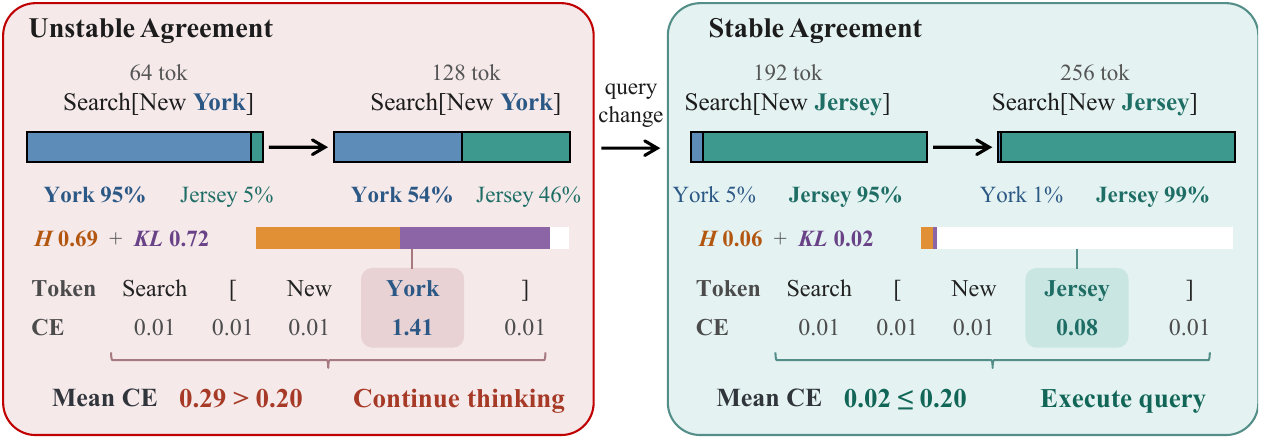}
\caption{Illustrative stopping decisions for two pairs of matching queries. Orange and purple show entropy and KL divergence at the highlighted token. The stopping rule uses the mean cross-entropy (CE) across all five tokens.}
\label{fig:token_ce}
\end{figure*}

Given valid probes at consecutive checkpoints $u=t-\Delta$ and $t$, \method{} first checks whether the complete candidate actions match token for token. If $A_t\ne A_u$, the model continues reasoning, avoiding the cost of computing cross-entropy. If $A_t=A_u$, the two actions have the same length $L$ and share the same action prefix $a_{t,<j}=a_{u,<j}$ at every position $j$. We can therefore compare the next-token distributions before and after $\Delta$ additional thinking tokens while holding the action prefix fixed.

Two probes can produce the same query even as the model's preference for the target entity weakens. This change may affect a single token in the entity name while the rest of the action remains highly predictable. We therefore assess both the model's certainty at each action position and the stability of its prediction across probes.

At action position $j$, let $p=P_t^{(j)}$ and $q=P_u^{(j)}$ denote the next-token distributions at the current and previous probes, respectively. Their full-vocabulary cross-entropy in nats is
\begin{equation}
\begin{aligned}
H(p,q) &= -\sum_{v\in\mathcal V}p(v)\log q(v)\\
       &= H(p) + D_{\mathrm{KL}}(p\parallel q).
\end{aligned}
\label{eq:step_ce}
\end{equation}
The entropy $H(p)$ measures uncertainty in the current prediction, while the KL divergence $D_{\mathrm{KL}}(p\parallel q)$ measures how much the distribution has changed since the previous probe.

To prevent longer actions from accumulating higher scores simply because they contain more tokens, we compute the mean cross-entropy over all $L$ action positions,
\begin{equation}
\bar{H}_{t,u} = \frac{1}{L}\sum_{j=1}^{L} H\bigl(P_t^{(j)}, P_u^{(j)}\bigr).
\label{eq:mean_ce}
\end{equation}
By Eq.~\eqref{eq:step_ce}, mean cross-entropy is the sum of the mean entropy at the current probe and the mean KL divergence between probes. A single threshold on this sum thus provides a joint criterion for certainty and stability without a separate weighting parameter. To avoid transferring full vocabulary distributions, we compute $\widehat{\bar H}_{t,u}$ from each probe's top 20 probabilities and residual mass at each position. Missing tokens receive the preceding probe's smallest reported probability.

\subsection{Early Stopping Decision}
\label{sec:stopping_decision}

In round $n$, a checkpoint $t$ belongs to $\mathcal{T}_n$ only if the probes at $u=t-\Delta$ and $t$ both yield valid candidate actions. For each $t\in\mathcal{T}_n$, we define the stopping policy as
\begin{equation}
\thickmuskip=3mu \medmuskip=2mu
\pi_{\mathrm{PAP\text{-}ACE}}(\mathcal{I}_{n,t})
= \mathbf{1}\!\left[A_t=A_u \land \widehat{\bar H}_{t,u}\le\tau\right],
\label{eq:early_stop}
\end{equation}
where $\mathbf{1}[\cdot]$ is the indicator function and $\tau$ is the mean cross-entropy threshold.

\method{} stops reasoning as soon as two consecutive probes produce identical actions with a mean cross-entropy at or below $\tau$. The agent executes the current candidate action directly, without decoding it again. If no checkpoint satisfies both conditions, the model generates the action as usual when reasoning ends naturally or reaches the token limit $B$.

In the final round ($n=R$), we further restrict $\mathcal{T}_n$ to checkpoints where the model proposes \texttt{Finish}, since no subsequent round remains in which to use newly retrieved evidence.

Figure~\ref{fig:token_ce} illustrates how the stopping rule distinguishes two pairs of matching queries. The first two probes agree on \texttt{Search[New York]}, but the model's preference for \texttt{York} weakens enough to push the mean cross-entropy above $\tau$. The model continues reasoning and revises its query. At the last two probes, it consistently favors \texttt{Jersey}, and the mean falls below $\tau$. \method{} then executes \texttt{Search[New Jersey]}. Algorithm~\ref{alg:pap-ace} summarizes one round.

\begin{algorithm}[t]
\caption{\method{} for one ReAct round}
\label{alg:pap-ace}
\small
\begin{algorithmic}[1]
\Statex \textbf{Input}\enspace Round $n$ with history $h_n$ and token cap $B$.
\Statex \textbf{Parameters}\enspace Model $p_\theta$, interval $\Delta$, threshold $\tau$.
\Statex \textbf{Output}\enspace The next action to execute.
\normalsize
\State $A_0 \gets \varnothing$
\For{$t=\Delta,2\Delta,\ldots$}
  \State Extend the main thought up to length $\min(t,B)$.
  \State \algorithmicif\ the thought ends or reaches $B$ \algorithmicthen\ \textbf{break}
  \State $(A_t,P_t)\gets\Call{Probe}{x_{n,t}}$ \Comment{Eq.~\eqref{eq:probe_distribution}}
  \If{$t \in \mathcal{T}_n$ \textbf{and} $A_t = A_{t-\Delta}$}
    \State $s \gets \widehat{\bar H}_{t,t-\Delta}$ from $(P_t,P_{t-\Delta})$
    \State \algorithmicif\ $s\le\tau$ \algorithmicthen\ \Return $A_t$
  \EndIf
\EndFor
\State \Return action decoded from the final thought prefix
\end{algorithmic}
\end{algorithm}

\section{Experimental Setting}
\label{sec:eval_protocol}
\begin{figure*}[t]
\centering
\begin{minipage}{0.9\textwidth}
\includegraphics[width=0.493\linewidth]{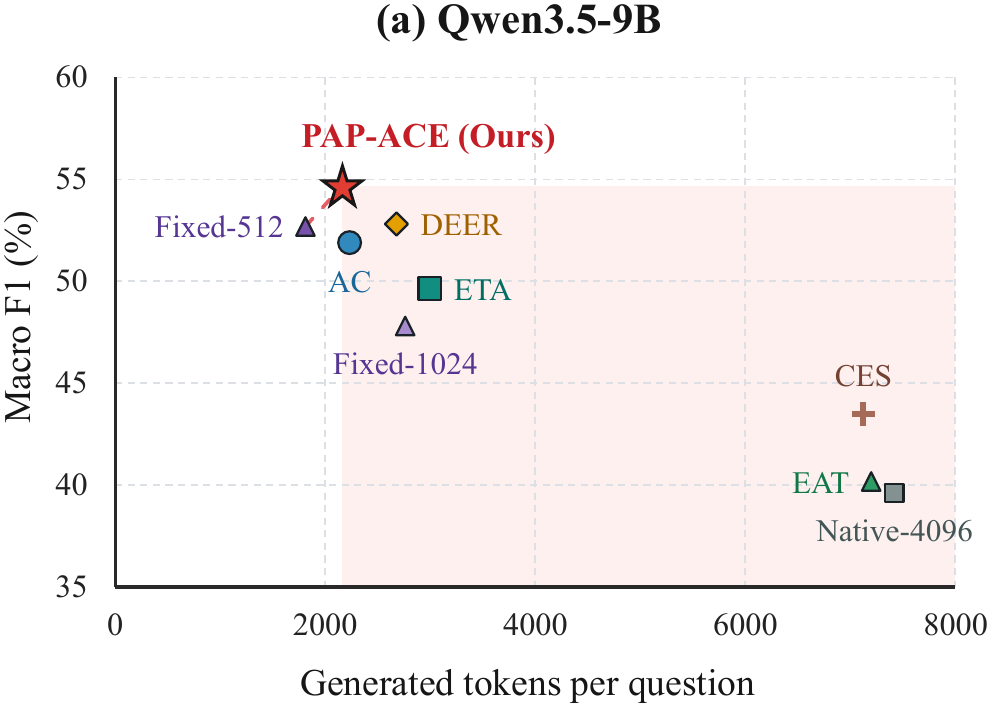}\hfill%
\includegraphics[width=0.493\linewidth]{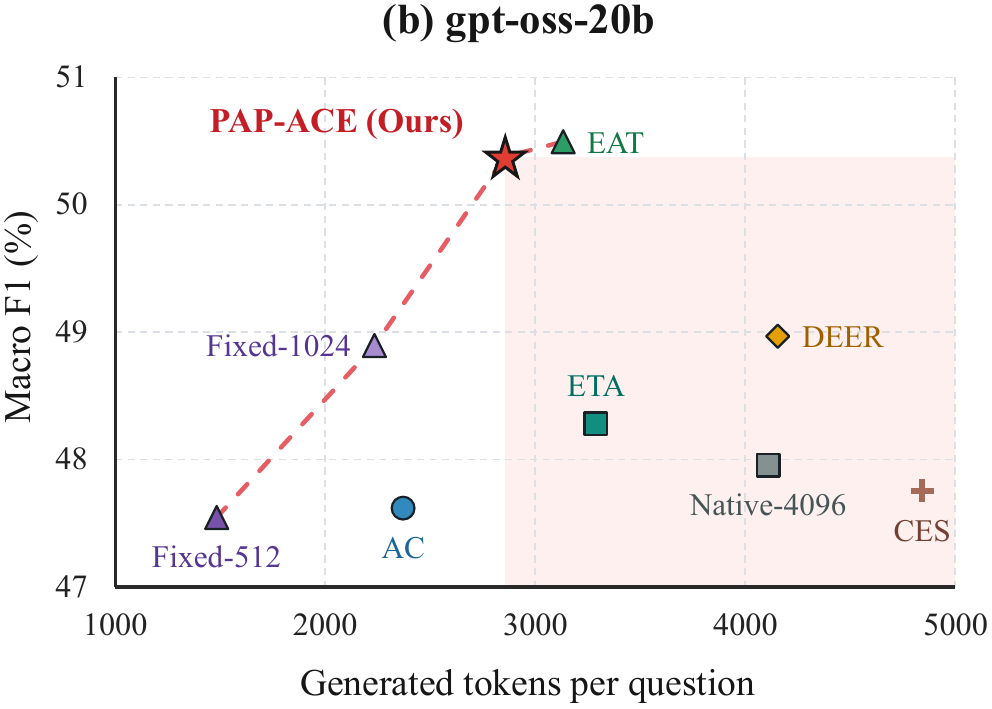}
\end{minipage}
\caption{\method{} is the only adaptive policy on the F1--token Pareto frontier (dashed) for both models. Policies in the shaded region use more tokens and achieve lower macro F1 than \method{}. Both metrics are averages over six benchmarks. Token counts include probes.}
\label{fig:overview}
\end{figure*}

\subsection{Models and Datasets}
\label{sec:models_datasets}

We test all policies on Qwen3.5-9B \citep{qwen2026qwen35} and gpt-oss-20b \citep{openai2025gptoss} using the same 1,125 questions, including all 125 from Bamboogle \citep{press2023bamboogle} and 200 sampled from each of HotpotQA \citep{yang2018hotpotqa}, 2WikiMultiHopQA \citep{ho20202wikimultihopqa}, MuSiQue \citep{trivedi2022musique}, FRAMES \citep{krishna2025frames}, and PopQA \citep{mallen2023popqa}.

\subsection{Baselines}
\label{sec:baselines}

Native-4096 uses no early stopping. We test five lower caps (0, 256, 512, 1,024, and 2,048 tokens). Table~\ref{tab:main_per_bench} includes Fixed-512 and Fixed-1024, which yield the highest macro F1 among fixed budgets on Qwen3.5-9B and gpt-oss-20b, respectively.

Among adaptive baselines, DEER \citep{deer2025} checks confidence at \emph{Wait} transitions. AC \citep{ac2025} checks action agreement at consecutive sentence boundaries and CES \citep{lee2026ces} at blank lines. EAT \citep{eat2025} tracks the variance of first-token entropy across paragraphs. ETA \citep{mitra2026eta} starts retrieval during reasoning and can stop once the result arrives and subsequent probes confirm the request.

\subsection{Evaluation Metrics}
\label{sec:evaluation_metrics}

Native-4096 and adaptive policies cap thinking at 4,096 tokens per round. We report the highest normalized token-overlap F1 across references (zero if unanswered), token use, and latency per question (Table~\ref{tab:main_per_bench}). We weight benchmarks equally.

Total generation per question is
\begin{equation}
G = G_{\text{thought}} + G_{\text{probe}} + G_{\text{action}},
\label{eq:total_cost}
\end{equation}
where $G_{\text{thought}}$ counts thinking tokens, $G_{\text{probe}}$ counts tokens generated for intermediate probes and scoring calls, and $G_{\text{action}}$ counts separately decoded action tokens. An action executed directly from a probe counts only toward $G_{\text{probe}}$.

\subsection{Inference Configuration}
\label{sec:inference_configuration}

All policies share a prompt and BM25 index per benchmark and allow seven rounds with one action each (\texttt{Search}, \texttt{Lookup}, or \texttt{Finish}). Each adaptive policy uses one configuration across models and benchmarks. For \method{}, we fix $\Delta=64$ thinking tokens and $\tau=0.20$ nats.

\section{Results and Analysis}
\label{sec:results}
\label{sec:analysis}
\subsection{Main Results}
\label{sec:main_results}
\begin{table*}[t]
\centering
\small
\setlength{\tabcolsep}{2.8pt}
\newcommand{\macroavgsep}{16pt}
\resizebox{\textwidth}{!}{%
\begin{tabular}{@{}lrrrrrrrrrrrr@{\hspace{\macroavgsep}}rrr@{}}
\toprule
\twoRowHeader{\textbf{Method}} & \multicolumn{2}{c}{\textbf{HotpotQA}}
& \multicolumn{2}{c}{\textbf{2Wiki}}
& \multicolumn{2}{c}{\textbf{MuSiQue}}
& \multicolumn{2}{c}{\textbf{Bamboogle}}
& \multicolumn{2}{c}{\textbf{FRAMES}}
& \multicolumn{2}{c@{\hspace{\macroavgsep}}}{\textbf{PopQA}}
& \multicolumn{3}{@{\hspace{\cmidrulekern}}c@{}}{\textbf{Macro Avg}} \\
\cmidrule(lr){2-3}\cmidrule(lr){4-5}\cmidrule(lr){6-7}\cmidrule(lr){8-9}\cmidrule(lr){10-11}
\cmidrule(lr{\dimexpr\cmidrulekern+\macroavgsep-\tabcolsep\relax}){12-13}\cmidrule(l){14-16}
& \textbf{F1}$\uparrow$ & \textbf{Tok}$\downarrow$
& \textbf{F1}$\uparrow$ & \textbf{Tok}$\downarrow$
& \textbf{F1}$\uparrow$ & \textbf{Tok}$\downarrow$
& \textbf{F1}$\uparrow$ & \textbf{Tok}$\downarrow$
& \textbf{F1}$\uparrow$ & \textbf{Tok}$\downarrow$
& \textbf{F1}$\uparrow$ & \textbf{Tok}$\downarrow$
& \textbf{F1}$\uparrow$ & \textbf{Tok}$\downarrow$ & \textbf{Wall}$\downarrow$ \\
\midrule
\multicolumn{16}{@{}l}{\textit{\textbf{Qwen3.5-9B} (6 benchmarks, $N=1{,}125$ questions)}} \\
\midrule
Native-4096 &
55.89 & 5,976 & 34.76 & 11,906 & 27.18 & 8,444 & 45.80 & 8,085 & 32.35 & 6,827 & 41.54 & 3,279 & 39.59 & 7,420 & 227.5s \\
Fixed-512 &
73.93 & 1,202 & 65.69 & 1,837 & 36.09 & 2,203 & 61.65 & 1,977 & 31.25 & 2,210 & 47.46 & 1,436 & 52.68 & 1,811 & 55.6s \\
Fixed-1024 &
68.14 & 2,021 & 53.65 & 3,594 & 33.03 & 3,218 & 56.84 & 2,764 & 32.06 & 3,115 & 43.07 & 1,855 & 47.80 & 2,761 & 85.4s \\
\cmidrule{1-16}
EAT &
56.72 & 6,052 & 41.74 & 10,914 & 26.93 & 8,110 & 42.16 & 8,410 & 30.86 & 6,528 & 42.58 & 3,169 & 40.17 & 7,197 & 439.6s \\
CES &
62.65 & 5,435 & 42.77 & 10,733 & 30.54 & 8,890 & 48.59 & 7,644 & 32.60 & 6,329 & 43.73 & 3,702 & 43.48 & 7,122 & 549.1s \\
AC &
73.32 & 1,333 & 62.82 & 1,937 & 36.94 & 2,950 & 59.95 & 2,446 & 34.16 & 2,803 & 44.16 & 1,923 & 51.89 & \underline{2,232} & 176.3s \\
DEER &
75.15 & 1,647 & 65.12 & 1,983 & 39.22 & 3,953 & 55.71 & 3,042 & 34.88 & 3,666 & 46.74 & 1,772 & \underline{52.80} & 2,677 & \underline{86.6s} \\
ETA &
72.95 & 2,057 & 60.18 & 2,552 & 36.27 & 3,838 & 52.56 & 4,110 & 29.35 & 3,295 & 46.42 & 2,124 & 49.62 & 2,996 & 169.8s \\
\rowcolor[gray]{0.95}
\textbf{\method{} (Ours)} &
76.13 & 1,103 & 62.91 & 1,659 & 39.94 & 2,999 & 66.37 & 2,440 & 36.85 & 2,872 & 45.99 & 1,913 & \textbf{54.70} & \textbf{2,164} & \textbf{86.3s} \\
\midrule
\multicolumn{16}{@{}l}{\textit{\textbf{gpt-oss-20b} (6 benchmarks, $N=1{,}125$ questions)}} \\
\midrule
Native-4096 &
68.89 & 2,816 & 63.46 & 4,375 & 29.36 & 4,324 & 53.05 & 3,098 & 29.02 & 5,394 & 43.93 & 4,642 & 47.95 & 4,108 & 41.3s \\
Fixed-512 &
67.90 & 1,249 & 58.93 & 1,434 & 30.64 & 1,601 & 56.22 & 1,321 & 26.52 & 1,870 & 45.05 & 1,422 & 47.54 & 1,483 & 15.5s \\
Fixed-1024 &
68.00 & 1,639 & 64.54 & 2,162 & 29.17 & 2,411 & 56.73 & 2,061 & 28.91 & 2,892 & 46.02 & 2,240 & 48.89 & 2,234 & 22.6s \\
\cmidrule{1-16}
EAT &
71.00 & 2,171 & 65.81 & 2,912 & 32.13 & 3,261 & 61.48 & 2,709 & 27.54 & 4,499 & 45.02 & 3,242 & \textbf{50.50} & 3,132 & 68.8s \\
CES &
65.82 & 2,788 & 60.52 & 4,016 & 31.39 & 5,482 & 58.10 & 4,373 & 26.54 & 7,152 & 44.15 & 5,239 & 47.75 & 4,842 & 77.1s \\
AC &
66.70 & 1,647 & 59.31 & 1,935 & 31.01 & 2,938 & 54.22 & 1,667 & 30.82 & 4,157 & 43.65 & 1,883 & 47.62 & \textbf{2,371} & 109.3s \\
DEER &
66.77 & 2,601 & 65.61 & 4,327 & 33.03 & 4,162 & 58.32 & 2,888 & 24.38 & 6,401 & 45.70 & 4,547 & 48.97 & 4,154 & \underline{43.9s} \\
ETA &
69.42 & 1,916 & 62.22 & 2,778 & 31.29 & 3,710 & 54.81 & 3,078 & 27.75 & 4,904 & 44.17 & 3,349 & 48.28 & 3,289 & 108.4s \\
\rowcolor[gray]{0.95}
\textbf{\method{} (Ours)} &
71.34 & 1,552 & 64.58 & 1,681 & 30.27 & 3,606 & 58.76 & 2,230 & 32.55 & 5,021 & 44.75 & 3,054 & \underline{50.38} & \underline{2,857} & \textbf{41.8s} \\
\bottomrule
\end{tabular}%
}
\caption{Seven-round ReAct results with normalized answer F1. \texttt{Tok} counts generated tokens per question, including probes, and \texttt{Wall} gives seconds per question. Macro averages weight the six benchmarks equally. Within each model, \textbf{bold} and \underline{underlining} mark the best and second-best adaptive policies in each macro column.}
\label{tab:main_per_bench}
\end{table*}

With one probe interval and threshold, \method{} improves answer F1 and reduces total token use relative to native reasoning on all six benchmarks for both models (Table~\ref{tab:main_per_bench}). On Qwen3.5-9B, macro F1 rises by 15.11 points while generation falls by 70.8\%. On the more concise gpt-oss-20b, macro F1 rises by 2.42 points with 30.5\% fewer tokens.

On Qwen3.5-9B, \method{} achieves the highest macro F1 and generates the fewest tokens among adaptive methods. It gains 1.89 F1 points over DEER, the strongest adaptive baseline by macro F1, while generating 19.2\% fewer tokens. On gpt-oss-20b, \method{} trails the highest-scoring method, EAT, by 0.12 points while using 8.8\% fewer tokens.

As Figure~\ref{fig:overview} shows, \method{} is the only adaptive method in Table~\ref{tab:main_per_bench} on the F1--token Pareto frontier for both models. To check whether this result depends on any one benchmark, we omit each in turn and average F1 and token use over the other five. Even when we include all fixed budgets, \method{} remains on the frontier in all six comparisons for each model.

Token savings translate into a 62.1\% reduction in mean wall-clock time on Qwen3.5-9B relative to native reasoning. On gpt-oss-20b, mean time changes little (41.8 vs.\ 41.3 seconds). Among adaptive methods, \method{} has the lowest mean time on both models, nearly tying DEER on Qwen3.5-9B.

\subsection{Adaptivity Across Models and Tasks}
\label{sec:adaptivity}

Across five fixed budgets, macro F1 peaks at 512 tokens on Qwen3.5-9B and 1,024 on gpt-oss-20b. On Qwen3.5-9B, raising the cap from 512 to 1,024 improves F1 by 0.80 points on FRAMES but lowers it by 12.04 on 2WikiMultiHopQA (Table~\ref{tab:main_per_bench}).

Compared with the best fixed budget for each model, \method{} gains 2.02 macro F1 points on Qwen3.5-9B and 1.48 on gpt-oss-20b while generating 19.5\% and 27.9\% more tokens per question, respectively.

To examine how stopping varies with task difficulty, we group benchmarks by mean F1 across methods for each model. Both models yield the same grouping. HotpotQA, 2WikiMultiHopQA, and Bamboogle form the easier group, while PopQA, MuSiQue, and FRAMES form the harder group.

\begin{table}[t]
\centering
\small
\setlength{\tabcolsep}{1.65pt}
\begin{tabular*}{\columnwidth}{@{\extracolsep{\fill}}lrrrrrrr@{}}
\toprule
\twoRowHeader{\textbf{Method}} & \multicolumn{3}{c}{\textbf{Easier (54--68 F1)}} & \multicolumn{3}{c}{\textbf{Harder (28--45 F1)}} & \twoRowHeader{\textbf{E$-$H}} \\
\cmidrule(lr){2-4}\cmidrule(lr){5-7}
& \textbf{Hot.} & \textbf{2Wiki} & \textbf{Bam.} & \textbf{Pop.} & \textbf{MuS.} & \textbf{FRM} & \\
\midrule
\multicolumn{8}{@{}l}{\textit{Qwen3.5-9B (early-stopped rounds, \%)}} \\
EAT & 5.8 & 9.3 & 6.6 & 2.1 & 4.8 & 3.5 & $+$3.8 \\
CES & 19.9 & 28.4 & 21.1 & 7.6 & 13.0 & 10.9 & $+$12.7 \\
AC & 42.2 & 51.0 & 61.6 & 43.2 & 53.7 & 37.1 & $+$6.9 \\
DEER & 27.1 & 33.8 & 45.8 & 14.0 & 25.7 & 13.6 & $+$17.8 \\
ETA & 32.3 & 45.1 & 44.2 & 29.4 & 39.4 & 39.2 & $+$4.6 \\
\rowcolor{ourrow}
\textbf{\method{}} & 54.2 & 61.2 & 63.9 & 38.5 & 44.4 & 31.3 & \textbf{$+$21.7} \\
\midrule
\multicolumn{8}{@{}l}{\textit{gpt-oss-20b (early-stopped rounds, \%)}} \\
EAT & 13.8 & 20.3 & 14.7 & 19.9 & 10.1 & 11.3 & $+$2.5 \\
CES & 16.1 & 18.9 & 18.7 & 25.8 & 10.9 & 12.1 & $+$1.6 \\
AC & 64.8 & 55.5 & 63.9 & 67.2 & 56.2 & 51.1 & $+$3.3 \\
DEER & 3.0 & 5.7 & 2.6 & 3.0 & 2.3 & 3.0 & $+$1.0 \\
ETA & 20.2 & 24.5 & 15.4 & 22.3 & 16.7 & 17.4 & $+$1.2 \\
\rowcolor{ourrow}
\textbf{\method{}} & 48.3 & 51.0 & 50.8 & 44.2 & 31.2 & 26.2 & \textbf{$+$16.2} \\
\bottomrule
\end{tabular*}
\caption{Fraction of ReAct rounds ended early (\%) for all adaptive policies in Table~\ref{tab:main_per_bench}, ordered from easier to harder benchmarks by cross-policy mean F1 (identical split on both backbones). \textbf{E$-$H} is the mean early-stop rate on the three easier benchmarks minus the three harder ones (percentage points).}
\label{tab:stopping_behavior}
\end{table}

Table~\ref{tab:stopping_behavior} reports the percentage of ReAct rounds in which each method stops reasoning early. On both models, \method{} shows the largest gap in mean early-stop rates between the two groups. On Qwen3.5-9B, the rate falls from 59.8\% on the easier benchmarks to 38.1\% on the harder ones, a gap of 21.7 percentage points. On gpt-oss-20b, the corresponding rates are 50.1\% and 33.9\%, a gap of 16.2 percentage points.

For DEER, the gap narrows from 17.8 percentage points on Qwen3.5-9B to 1.0 point on gpt-oss-20b. On gpt-oss-20b, none of the five adaptive baselines shows a gap larger than 3.3 percentage points.

Even on the more concise gpt-oss-20b, \method{} stops reasoning less frequently on harder benchmarks. The probe interval fixes when the agent checks its next action, while the model's confidence in that action and the stability of its preference determine how much longer it reasons. This distinction allows the same stopping rule to adapt to both models.

\subsection{Analysis of Early Stopping Decisions}
\label{sec:action_trajectories}

We examine two questions on Qwen3.5-9B. Can \method{} retrieve the same evidence as another adaptive method with fewer thinking tokens? When consecutive probes agree, can further reasoning still change the action the agent executes?

We compare \method{} with DEER, the adaptive baseline with the highest macro F1 on Qwen3.5-9B (Table~\ref{tab:main_per_bench}). We pair the first rounds of all 200 questions in our 2WikiMultiHopQA sample so that differences in prior retrieval history cannot affect the comparison.

\method{} uses fewer thinking tokens than DEER in 170 of the 200 first rounds. In 163 of these 170 rounds (95.9\%), both methods issue identical queries and retrieve the same articles in the same order. Across these 163 rounds, \method{} saves a median of 124 thinking tokens.

Agreement alone can still lead to premature stopping. Across HotpotQA, 2WikiMultiHopQA, and FRAMES, we identify 703 rounds in which the first two probes propose the same retrieval action but the mean cross-entropy exceeds $\tau$. In these rounds, \method{} continues reasoning after the second probe. The agent ultimately executes a different action in 446 of the 703 rounds (63.4\%). In 330 of these 446 revisions (74.0\%), only the argument changes. Comparing tool names alone would miss these revisions, highlighting the importance of assessing predictions for the entire action, including its argument.

To examine how these revisions affect retrieval results, we compare 60 pairs of original and revised search queries on 2WikiMultiHopQA for which retrieval logs cover both queries. Eleven revised queries retrieve at least one annotated supporting article that the agent had not retrieved in earlier rounds, compared with four original queries.

For example, in one 2WikiMultiHopQA episode, both probes propose \texttt{Search[Sonia Gandhi]} even though the agent has already retrieved her article. The mean cross-entropy exceeds $\tau$, so \method{} continues reasoning. The agent then issues \texttt{Search[Maneka Gandhi]}, retrieves the missing supporting article, and answers the question in the next round.

\subsection{Ablation Study}
\label{sec:component_ablations}

\begin{table}[t]
\centering
\small
\begin{tabular*}{\columnwidth}{@{\extracolsep{\fill}}lrrr@{}}
\toprule
\textbf{Stopping rule} & \textbf{F1} & \textbf{Tokens} & \textbf{Time (s)} \\
\midrule
\multicolumn{4}{@{}l}{\textit{Qwen3.5-9B, $\Delta=64$}} \\
\rowcolor{ourrow}
\textbf{Full \method{}} & 54.70 & 2,164 & 86.3 \\
w/o cross-entropy & 48.12 & 1,331 & 54.5 \\
w/o final-round guard & 54.31 & 2,136 & -- \\
\midrule
\multicolumn{4}{@{}l}{\textit{gpt-oss-20b, $\Delta=64$}} \\
\rowcolor{ourrow}
\textbf{Full \method{}} & 50.38 & 2,857 & 41.8 \\
w/o cross-entropy & 46.15 & 883 & 12.6 \\
w/o final-round guard & 50.30 & 2,834 & -- \\
\bottomrule
\end{tabular*}
\caption{Stopping-rule ablations on 1,125 questions per model ($\Delta=64$, $\tau=0.20$ nats), with equal weight for each benchmark. Guard ablation scores and tokens come from replay. A dash denotes unmeasured wall time.}
\label{tab:ablations}
\end{table}

We remove the mean cross-entropy check and the final-round guard separately, keeping the 64-token probe interval and exact action agreement fixed.

Without the cross-entropy check, the agent acts at the first eligible match. This policy uses fewer tokens but loses 6.58 macro F1 points on Qwen3.5-9B and 4.23 on gpt-oss-20b (Table~\ref{tab:ablations}). As the trajectories in Section~\ref{sec:action_trajectories} illustrate, acting at the first match can prevent the agent from revising a repeated query to retrieve new evidence.

The final-round guard has a smaller effect. Allowing early retrieval when no round remains to use its results lowers macro F1 by 0.38 and 0.08 points, respectively, in replay.

\subsection{Computational Overhead}
\label{sec:serving_costs}

Probes account for 11.1\% of tokens on Qwen3.5-9B and 12.2\% on gpt-oss-20b, yet nearly half of all requests. Pausing reasoning for each probe may explain why saving 30.5\% of tokens on gpt-oss-20b barely changes latency.

Overlapping probes with reasoning could reduce latency at the cost of discarding tokens generated past the stopping point.

\section{Related Work}
\label{sec:related}
\paragraph{Search Agents}
ReAct \citep{yao2023react} interleaves reasoning and actions, while IRCoT \citep{trivedi2023ircot} uses intermediate reasoning to guide retrieval and retrieved evidence to guide further reasoning.
Adaptive-RAG \citep{jeong2024adaptive} selects a retrieval strategy based on question complexity, and AutoSearch \citep{autosearch2026} learns to avoid redundant searches.
Probe\&Prefill \citep{when2tool2026} predicts whether a tool call is needed. \method{} reduces reasoning even when a search is necessary.

\paragraph{Efficient Reasoning in Large Language Models}
Extra reasoning can yield little benefit on simple problems \citep{chen2025overthinking} or lead models to revisit similar states during retrieval \citep{smr2025}.
s1 \citep{s1budget2025} enforces a decoding budget, and TALE \citep{tale2025} estimates one per problem. Such budgets do not specify how much reasoning each search decision requires.
Other work studies when to deliberate \citep{race2026,deliberation2026} and how to steer reasoning \citep{acts2026}.
STACK \citep{stack2026} uses entropy and shifts in answer distributions to compress reasoning traces for preference training.
\method{} adapts reasoning length to each round at inference time without additional training.

\paragraph{Early Stopping of Reasoning}
DEER \citep{deer2025} measures confidence in provisional answers, and EAT \citep{eat2025} tracks first-token entropy.
Answer Consistency \citep[AC;][]{ac2025} and the stability variant of CES \citep{lee2026ces} check successive predictions for agreement.
Dynasor \citep{certaindex2025} probes answers at fixed token intervals and checks consistency over a sliding window.
In long-context reading, ACS \citep{acsreading2026} tests answer confidence and stability across chunks.
Learned probes predict when to stop \citep{thoughtcal2025,learnstop2026}. TSDS \citep{tsds2026} detects action convergence and defers uncertain actions to the cloud.
ETA \citep{mitra2026eta} stops when tool calls agree, the model is likely to issue a call, and the speculative result arrives.
Even when consecutive probes yield identical actions, the model's token preferences may still change. \method{} uses mean cross-entropy between aligned action-token distributions to assess both uncertainty and stability.

\section{Conclusion}
\label{sec:conclusion}
We introduced \method{}, a training-free method for reducing redundant intra-round reasoning in search agents. On both models, \method{} improves macro F1 and reduces token use relative to native reasoning. Among the adaptive methods evaluated, only \method{} lies on the F1--token Pareto frontier for both models. Identical actions can mask uncertainty or shifts in token distributions. Checking mean cross-entropy helps prevent premature stopping in these cases.

\section*{Limitations}
Due to computational constraints, we evaluate two open-weight reasoning models in a seven-round ReAct setting over fixed retrieval corpora, using a single random seed per policy. Extending \method{} to additional model families, longer-horizon tool-use environments, and multiple random seeds is left for future work.

As with other confidence-based stopping rules, \method{} relies on the model's own action distributions and cannot detect cases where the model is consistently overconfident in an incorrect query; conversely, requiring exact token-level agreement may defer stopping when equivalent queries are phrased differently. Finally, \method{} requires an inference interface that supports mid-thought probing and next-token log probabilities. We measured wall-clock time using synchronous requests with prefix caching.

\section*{Ethical Considerations}
All experiments use public question-answering benchmarks with read-only access to fixed retrieval corpora, and the agents submit answers solely for benchmark scoring.

\bibliography{references}

@inproceedings{yao2023react,
  title={{ReAct}: Synergizing Reasoning and Acting in Language Models},
  author={Yao, Shunyu and Zhao, Jeffrey and Yu, Dian and Du, Nan and Shafran, Izhak and Narasimhan, Karthik and Cao, Yuan},
  booktitle={The Eleventh International Conference on Learning Representations},
  url={https://openreview.net/forum?id=WE_vluYUL-X},
  year={2023}
}

@inproceedings{yang2018hotpotqa,
  title={{HotpotQA}: A Dataset for Diverse, Explainable Multi-hop Question Answering},
  author={Yang, Zhilin and Qi, Peng and Zhang, Saizheng and Bengio, Yoshua and Cohen, William and Salakhutdinov, Ruslan and Manning, Christopher D.},
  booktitle={Proceedings of the 2018 Conference on Empirical Methods in Natural Language Processing (EMNLP)},
  pages={2369--2380},
  year={2018}
}

@inproceedings{trivedi2023ircot,
  title={Interleaving Retrieval with Chain-of-Thought Reasoning for Knowledge-Intensive Multi-Step Questions},
  author={Trivedi, Harsh and Balasubramanian, Niranjan and Khot, Tushar and Sabharwal, Ashish},
  booktitle={Proceedings of the 61st Annual Meeting of the Association for Computational Linguistics (Volume 1: Long Papers)},
  pages={10014--10037},
  url={https://aclanthology.org/2023.acl-long.557/},
  year={2023}
}

@inproceedings{jeong2024adaptive,
  title={Adaptive-{RAG}: Learning to Adapt Retrieval-Augmented Large Language Models through Question Complexity},
  author={Jeong, Soyeong and Baek, Jinheon and Cho, Sukmin and Hwang, Sung Ju and Park, Jong},
  booktitle={Proceedings of the 2024 Conference of the North American Chapter of the Association for Computational Linguistics: Human Language Technologies (Volume 1: Long Papers)},
  pages={7036--7050},
  url={https://aclanthology.org/2024.naacl-long.389/},
  year={2024}
}

@inproceedings{ho20202wikimultihopqa,
  title={Constructing A Multi-hop {QA} Dataset for Comprehensive Evaluation of Reasoning Steps},
  author={Ho, Xanh and Duong Nguyen, Anh-Khoa and Sugawara, Saku and Aizawa, Akiko},
  booktitle={Proceedings of the 28th International Conference on Computational Linguistics (COLING)},
  pages={6609--6625},
  year={2020}
}

@article{trivedi2022musique,
  title={{MuSiQue}: Multihop Questions via Single-hop Question Composition},
  author={Trivedi, Harsh and Balasubramanian, Niranjan and Khot, Tushar and Sabharwal, Ashish},
  journal={Transactions of the Association for Computational Linguistics (TACL)},
  volume={10},
  pages={539--554},
  year={2022}
}

@inproceedings{press2023bamboogle,
  title={Measuring and Narrowing the Compositionality Gap in Language Models},
  author={Press, Ofir and Zhang, Muru and Min, Sewon and Schmidt, Ludwig and Smith, Noah A. and Lewis, Mike},
  booktitle={Findings of the Association for Computational Linguistics: EMNLP 2023},
  pages={5687--5711},
  year={2023}
}

@inproceedings{krishna2025frames,
  title={Fact, Fetch, and Reason: A Unified Evaluation of Retrieval-Augmented Generation},
  author={Krishna, Satyapriya and Krishna, Kalpesh and Mohananey, Anhad and Schwarcz, Steven and Stambler, Adam and Upadhyay, Shyam and Faruqui, Manaal},
  booktitle={Proceedings of the 2025 Conference of the Nations of the Americas Chapter of the Association for Computational Linguistics: Human Language Technologies (Volume 1: Long Papers)},
  pages={4745--4759},
  url={https://aclanthology.org/2025.naacl-long.243/},
  year={2025}
}

@inproceedings{mallen2023popqa,
  title={When Not to Trust Language Models: Investigating Effectiveness of Parametric and Non-Parametric Memories},
  author={Mallen, Alex and Asai, Akari and Zhong, Victor and Das, Rajarshi and Khashabi, Daniel and Hajishirzi, Hannaneh},
  booktitle={Proceedings of the 61st Annual Meeting of the Association for Computational Linguistics (ACL)},
  pages={9802--9822},
  year={2023}
}

@inproceedings{ac2025,
  title={Answer Convergence as a Signal for Early Stopping in Reasoning},
  author={Liu, Xin and Wang, Lu},
  booktitle={Proceedings of the 2025 Conference on Empirical Methods in Natural Language Processing},
  pages={17896--17907},
  url={https://aclanthology.org/2025.emnlp-main.904/},
  year={2025}
}

@inproceedings{deer2025,
  title={Dynamic Early Exit in Reasoning Models},
  author={Yang, Chenxu and Si, Qingyi and Duan, Yongjie and Zhu, Zheliang and Zhu, Chenyu and Li, Qiaowei and Chen, Minghui and Lin, Zheng and Wang, Weiping},
  booktitle={The Fourteenth International Conference on Learning Representations},
  url={https://openreview.net/forum?id=NpU7ZXafRi},
  year={2026}
}

@article{eat2025,
  title={Entropy After {\texttt{\textless/Think\textgreater}} for Reasoning Model Early Exiting},
  author={Wang, Xi and McInerney, James and Wang, Lequn and Kallus, Nathan},
  journal={arXiv preprint arXiv:2509.26522},
  url={https://arxiv.org/abs/2509.26522},
  year={2025}
}

@inproceedings{lee2026ces,
  title={Calibration-Free Early Stopping for Chain-of-Thought Reasoning via {E}-processes},
  author={Lee, Dong-Jae and Han, Gyojin and Kim, Junmo},
  booktitle={Findings of the Association for Computational Linguistics: EMNLP 2026},
  pages={35798--35814},
  url={https://aclanthology.org/2026.findings-emnlp.1677/},
  year={2026}
}

@inproceedings{lewis2020rag,
  title={Retrieval-Augmented Generation for Knowledge-Intensive {NLP} Tasks},
  author={Patrick Lewis and Ethan Perez and Aleksandra Piktus and Fabio Petroni and Vladimir Karpukhin and Naman Goyal and Heinrich K{\"u}ttler and Mike Lewis and Wen-tau Yih and Tim Rockt{\"a}schel and Sebastian Riedel and Douwe Kiela},
  booktitle={Advances in Neural Information Processing Systems},
  volume={33},
  url={https://proceedings.nips.cc/paper/2020/hash/6b493230205f780e1bc26945df7481e5-Abstract.html},
  year={2020}
}

@inproceedings{searchr12025,
  title={{Search-R1}: Training {LLMs} to Reason and Leverage Search Engines with Reinforcement Learning},
  author={Bowen Jin and Hansi Zeng and Zhenrui Yue and Jinsung Yoon and Sercan Arik and Dong Wang and Hamed Zamani and Jiawei Han},
  booktitle={Conference on Language Modeling},
  url={https://proceedings.colm.cc/paper_files/paper/2025/hash/1377f76686d56439a2bd7a91859972f5-Abstract-Conference.html},
  year={2025}
}

@inproceedings{autosearch2026,
  title={{AutoSearch}: Adaptive Search Depth for Efficient Agentic {RAG} via Reinforcement Learning},
  author={Sun, Jingbo and Chong, Wenyue and Tu, Songjun and Zhang, Qichao and Zhang, Yaocheng and Chai, Jiajun and Wang, Xiaohan and Lin, Wei and Yin, Guojun and Zhao, Dongbin},
  booktitle={Findings of the {A}ssociation for {C}omputational {L}inguistics: {ACL} 2026},
  pages={28059--28079},
  url={https://aclanthology.org/2026.findings-acl.1399/},
  year={2026}
}

@inproceedings{smr2025,
  title={From Token to Action: State Machine Reasoning to Mitigate Overthinking in Information Retrieval},
  author={Lee, Dohyeon and Jeong, Yeonseok and Hwang, Seung-won},
  booktitle={Findings of the {A}ssociation for {C}omputational {L}inguistics: {EMNLP} 2025},
  pages={7048--7064},
  url={https://aclanthology.org/2025.findings-emnlp.371/},
  year={2025}
}

@inproceedings{s1budget2025,
  title={{s1}: Simple test-time scaling},
  author={Muennighoff, Niklas and Yang, Zitong and Shi, Weijia and Li, Xiang Lisa and Fei-Fei, Li and Hajishirzi, Hannaneh and Zettlemoyer, Luke and Liang, Percy and Cand{\`e}s, Emmanuel and Hashimoto, Tatsunori},
  booktitle={Proceedings of the 2025 Conference on Empirical Methods in Natural Language Processing},
  pages={20275--20321},
  url={https://aclanthology.org/2025.emnlp-main.1025/},
  year={2025}
}

@inproceedings{tale2025,
  title={Token-Budget-Aware {LLM} Reasoning},
  author={Han, Tingxu and Wang, Zhenting and Fang, Chunrong and Zhao, Shiyu and Ma, Shiqing and Chen, Zhenyu},
  booktitle={Findings of the Association for Computational Linguistics: ACL 2025},
  pages={24842--24855},
  url={https://aclanthology.org/2025.findings-acl.1274/},
  year={2025}
}

@inproceedings{certaindex2025,
  title={Efficiently Scaling {LLM} Reasoning with {Certaindex}},
  author={Yichao Fu and Junda Chen and Siqi Zhu and Zheyu Fu and Zhongdongming Dai and Yonghao Zhuang and Yian Ma and Aurick Qiao and Tajana Rosing and Ion Stoica and Hao Zhang},
  booktitle={Advances in Neural Information Processing Systems},
  volume={38},
  url={https://proceedings.neurips.cc/paper_files/paper/2025/file/d037fd021c9aace128b8ce25001cdb6c-Paper-Conference.pdf},
  year={2025}
}

@article{acsreading2026,
  title={The Model Knows When to Stop: Training-Free Early Stopping for Long-Context Reading},
  author={Muath Alyobi and Mohamed Eltahir and Almoayyad Abuljdail and Riyadh Almutawa and Tanveer Hussain and Naeemullah Khan},
  journal={arXiv preprint arXiv:2609.34590},
  url={https://arxiv.org/abs/2609.34590},
  year={2026}
}

@article{race2026,
  title={When Should Agents Think? Adaptive Reasoning via Cross-Turn Estimation},
  author={Yiruo Cheng and Shen Huang and Xiaoshuai Song and Jiejun Tan and Guanting Dong and Pengjun Xie and Ji-Rong Wen and Zhicheng Dou},
  journal={arXiv preprint arXiv:2610.12061},
  url={https://arxiv.org/abs/2610.12061},
  year={2026}
}

@inproceedings{deliberation2026,
  title={Deliberation on Demand: Selective Deep Thinking for Language Agents},
  author={Chen, Junnian and Lian, Jianxun and Cao, Qinlu and Liu, Chunlin and Zhang, Jiwei and Zhou, Mingyang and Liao, Hao},
  booktitle={Findings of the Association for Computational Linguistics: EMNLP 2026},
  pages={22303--22331},
  url={https://aclanthology.org/2026.findings-emnlp.1053/},
  year={2026}
}

@inproceedings{acts2026,
  title={Agentic Chain-of-Thought Steering for Efficient and Controllable {LLM} Reasoning},
  author={Xia, Yu and Xie, Zhouhang and Xu, Xin and Kang, Byungkyu and Lamba, Prarit and Gao, Xiang and McAuley, Julian},
  booktitle={Findings of the {A}ssociation for {C}omputational {L}inguistics: {EMNLP} 2026},
  pages={15435--15454},
  url={https://aclanthology.org/2026.findings-emnlp.735/},
  year={2026}
}

@article{when2tool2026,
  title={{LLM} Agents Already Know When to Call Tools -- Even Without Reasoning},
  author={Chung-En Sun and Linbo Liu and Ge Yan and Zimo Wang and Tsui-Wei Weng},
  journal={arXiv preprint arXiv:2605.09252},
  url={https://arxiv.org/abs/2605.09252},
  year={2026}
}

@inproceedings{thoughtcal2025,
  title={Thought calibration: Efficient and confident test-time scaling},
  author={Wu, Menghua and Zhou, Cai and Bates, Stephen and Jaakkola, Tommi},
  booktitle={Proceedings of the 2025 Conference on Empirical Methods in Natural Language Processing},
  pages={14291--14305},
  url={https://aclanthology.org/2025.emnlp-main.722/},
  year={2025}
}

@inproceedings{stack2026,
  title={Think Less, Know More: State-Aware Reasoning Compression with Knowledge Guidance for Efficient Reasoning},
  author={Sui, Yi and Li, Chaozhuo and Song, Dawei},
  booktitle={Findings of the Association for Computational Linguistics: ACL 2026},
  pages={22470--22491},
  url={https://aclanthology.org/2026.findings-acl.1128/},
  year={2026}
}

@article{tsds2026,
  title={Think Short, Defer Smart, Act, and Repeat: Calibrated Reasoning and Uncertainty-Aware Deferral for Edge {LLM} Agents},
  author={Amirmohammad Farzaneh and Osvaldo Simeone},
  journal={arXiv preprint arXiv:2607.26865},
  url={https://arxiv.org/abs/2607.26865},
  year={2026}
}

@article{mitra2026eta,
  title={{ETA}: Exit on Tool Arrival in Speculative Agent Loops},
  author={Mitra, Saptarshi and Zhu, Xuan and Kukkala, Rohith and Huang, Sitao and Vijayan, Karthik},
  journal={arXiv preprint arXiv:2611.23239},
  year={2026},
  url={https://arxiv.org/abs/2611.23239}
}

@article{learnstop2026,
  title={When Does Learning to Stop Help? A Cost-Aware Study of Early Exits in Reasoning Models},
  author={Dong, Zhe and Qin, Fang and Shah, Manish},
  journal={arXiv preprint arXiv:2606.30852v2},
  year={2026},
  url={https://arxiv.org/abs/2606.30852v2}
}

@inproceedings{vu2024freshllms,
  title={{FreshLLMs}: Refreshing Large Language Models with Search Engine Augmentation},
  author={Vu, Tu and Iyyer, Mohit and Wang, Xuezhi and Constant, Noah and Wei, Jerry and Wei, Jason and Tar, Chris and Sung, Yun-Hsuan and Zhou, Denny and Le, Quoc and Luong, Thang},
  booktitle={Findings of the Association for Computational Linguistics: ACL 2024},
  pages={13697--13720},
  doi={10.18653/v1/2024.findings-acl.813},
  url={https://aclanthology.org/2024.findings-acl.813/},
  year={2024}
}

@inproceedings{wei2022cot,
  title={Chain-of-Thought Prompting Elicits Reasoning in Large Language Models},
  author={Wei, Jason and Wang, Xuezhi and Schuurmans, Dale and Bosma, Maarten and Ichter, Brian and Xia, Fei and Chi, Ed and Le, Quoc V. and Zhou, Denny},
  booktitle={Advances in Neural Information Processing Systems},
  volume={35},
  doi={10.52202/068431-1800},
  url={https://proceedings.neurips.cc/paper_files/paper/2022/hash/9d5609613524ecf4f15af0f7b31abca4-Abstract-Conference.html},
  year={2022}
}

@inproceedings{chen2025overthinking,
  title={Do {NOT} Think That Much for 2+3=? {O}n the Overthinking of Long Reasoning Models},
  author={Chen, Xingyu and Xu, Jiahao and Liang, Tian and He, Zhiwei and Pang, Jianhui and Yu, Dian and Song, Linfeng and Liu, Qiuzhi and Zhou, Mengfei and Zhang, Zhuosheng and Wang, Rui and Tu, Zhaopeng and Mi, Haitao and Yu, Dong},
  booktitle={Proceedings of the 42nd International Conference on Machine Learning},
  series={Proceedings of Machine Learning Research},
  volume={267},
  pages={9487--9499},
  publisher={PMLR},
  url={https://proceedings.mlr.press/v267/chen25bx.html},
  year={2025}
}

@inproceedings{yang2024sweagent,
  title={{SWE}-agent: Agent-Computer Interfaces Enable Automated Software Engineering},
  author={Yang, John and Jimenez, Carlos E. and Wettig, Alexander and Lieret, Kilian and Yao, Shunyu and Narasimhan, Karthik and Press, Ofir},
  booktitle={Advances in Neural Information Processing Systems},
  volume={37},
  year={2024},
  doi={10.52202/079017-1601}
}

@misc{qwen2026qwen35,
  title={{Qwen3.5}: Towards Native Multimodal Agents},
  author={{Qwen Team}},
  year={2026},
  url={https://qwen.ai/blog?id=qwen3.5}
}

@article{openai2025gptoss,
  title={{gpt-oss-120b} \& {gpt-oss-20b} Model Card},
  author={{OpenAI}},
  journal={arXiv preprint arXiv:2508.10925},
  year={2025},
  url={https://arxiv.org/abs/2508.10925}
}

\end{document}